\PassOptionsToPackage{unicode}{hyperref}
\PassOptionsToPackage{hyphens}{url}
\documentclass[
]{article}
\usepackage{xcolor}
\usepackage{float}
\usepackage{amsmath,amssymb}
\usepackage[numbers]{natbib}
\usepackage{iftex}
\usepackage[margin=0.75in]{geometry}
\ifPDFTeX
  \usepackage[T1]{fontenc}
  \usepackage[utf8]{inputenc}
  \usepackage{textcomp} 
\else 
  \usepackage{unicode-math} 
  \defaultfontfeatures{Scale=MatchLowercase}
  \defaultfontfeatures[\rmfamily]{Ligatures=TeX,Scale=1}
\fi
\usepackage{lmodern}
\ifPDFTeX\else
\usepackage{pdflscape}
\usepackage{rotating}
\fi
\IfFileExists{upquote.sty}{\usepackage{upquote}}{}
\IfFileExists{microtype.sty}{
  \usepackage[]{microtype}
  \UseMicrotypeSet[protrusion]{basicmath} 
}{}
\makeatletter
\@ifundefined{KOMAClassName}{
  \IfFileExists{parskip.sty}{%
    \usepackage{parskip}
  }{
    \setlength{\parindent}{0pt}
    \setlength{\parskip}{6pt plus 2pt minus 1pt}}
}{
  \KOMAoptions{parskip=half}}
\makeatother
\usepackage{graphicx}
\makeatletter
\newsavebox\pandoc@box
\newcommand*\pandocbounded[1]{
  \sbox\pandoc@box{#1}%
  \Gscale@div\@tempa{\textheight}{\dimexpr\ht\pandoc@box+\dp\pandoc@box\relax}%
  \Gscale@div\@tempb{\linewidth}{\wd\pandoc@box}%
  \ifdim\@tempb\p@<\@tempa\p@\let\@tempa\@tempb\fi
  \ifdim\@tempa\p@<\p@\scalebox{\@tempa}{\usebox\pandoc@box}%
  \else\usebox{\pandoc@box}%
  \fi%
}
\def\fps@figure{htbp}
\makeatother
\usepackage{bookmark}
\IfFileExists{xurl.sty}{\usepackage{xurl}}{} 
\hypersetup{
  pdftitle={Aspirational Safety: Appraising OpenAI's Safety Cases for Frontier AI Training},
  hidelinks,
  pdfcreator={LaTeX via pandoc}}

\title{\protect\phantomsection\label{_ag2t9yq3oits}{}\textbf{Aspirational Safety}

Appraising OpenAI's Safety Case for Frontier AI Training}

\author{}
\date{}

\begin{document}
\maketitle

\maketitle
\begin{center}
  \textbf{Ibrahim Habli\textsuperscript{1,2,3,*}, Shaun Feakins\textsuperscript{1,3}, Laura Fearnley\textsuperscript{1,2,3}, John McDermid\textsuperscript{1,2,3}, Ana MacIntosh\textsuperscript{1,2,3}, Phillip Morgan\textsuperscript{1,4}}\\[6pt]
  \small
  \textsuperscript{1}UKRI AI Centre for Doctoral Training in Safe Artificial Intelligence Systems (SAINTS)\\
  \textsuperscript{2}Centre for Assuring Autonomy (CfAA)\\
  \textsuperscript{3}Institute for Safe Autonomy (ISA)\\
  \textsuperscript{4}York Law School\\
  University of York, United Kingdom\\[4pt]
  \textsuperscript{*}Corresponding author: \texttt{Ibrahim.Habli@york.ac.uk}
\end{center}

\section{Abstract}\label{abstract}

Frontier AI safety cases are moving from sketches to practice. A safety case is a structured, evidence-based argument that a system is acceptably safe for a defined application and environment. Use of safety cases is long-established best practice in safety-critical industries. OpenAI's safety case framework for frontier model training is a welcome step towards greater transparency. This paper appraises the framework's initial guidelines by modelling its reasoning systematically as a Goal Structuring Notation (GSN) argument pattern, focusing on its \textit{Technical safeguards} module across alignment training, containment and monitoring. Our analysis shows that while OpenAI's approach builds on established safety-critical principles, key elements remain underspecified, including the top-level safety claim, target hazards and identification of unacceptable harms. The framework also leaves open how monitoring can keep pace with rapid capability gains. We conclude that clearly defined, open safety cases backed by robust evaluations will give embedded assessors and external auditors a more systematic basis for risk-based scrutiny. As frontier capabilities advance, this rigour is essential to earn justified public confidence.

\section{Introduction}\label{introduction}

A safety case is a structured argument, supported by a body of evidence,
showing that a system is acceptably safe for a particular application in
a specific environment \cite{kelly1998arguing}\cite{bishop2000methodology}. It represents best practice across
safety-critical industries, and is mandated in a number of contexts by standards and regulators \cite{sujan2016should}.

A safety case rests on a premise of openness: clearly communicating
evidence, rationale, assumptions, trade-offs and uncertainties for
internal review and external scrutiny to establish justified confidence
in, and accountability for, the design and deployment of complex
systems. The more novel, complex and critical a system is, the greater
the need for a transparent and robust safety case \cite{habli2021safety}. Frontier AI systems
have rapidly become some of the economy's most complex technological
innovations, with recent incidents involving autonomous, uncontained hacking
during training \cite{openai2026huggingface}, indicating the importance of taking a safety perspective.

OpenAI has recently published its initial guidelines for developing safety cases \cite{openai2026towards},
marking a welcome move towards greater transparency and an important
initial step in developing safety cases for frontier AI. We are
terming this work OpenAI's Safety Case Framework (SCF). Along with other
leading AI labs, the company has warned of the potentially catastrophic
risks posed by frontier systems \cite{bbc2026amodei}. Drawing on, and adapting,
long-established practices from safety-critical industries, with decades
of experience managing large-scale risks in complex sociotechnical
settings, is a move in the right direction.

OpenAI describes its SCF as an ``\textit{aspirational north star}'' \cite{openai2026towards}, acknowledging
that the emergent complexity of AI capabilities means safety case
practices have yet to be codified into its frontier AI training. Closing
this gap is urgent. A safety case should shape and inform the training
and testing of frontier AI models from the outset, rather than act
merely as a confirmatory exercise or a reactive measure after an
incident occurs. OpenAI's SCF indicates this is the aim for their safety
case work. Work is progressing rapidly: OpenAI placed embedded
auditors into their organisation, from Transluce, Apollo
Research, Goodfire and METR \cite{openai2026embeddedassessments}, and towards the end  of 2026 continued to publish safety-related work
over the course of October and November \cite{openai2026managingrisk}.

\subsection{Aim}\label{Aim}

This paper responds to OpenAI\textquotesingle s invitation for feedback
by subjecting its training safety case proposals to the same rigour
expected in established safety-critical domains. It models OpenAI's frontier AI training safety case argument using the
Goal Structuring Notation (GSN) \cite{scsc2021goal}, a systematic method for representing complex argument structures that is widely accepted across safety-critical sectors. Given the abstract nature of
OpenAI\textquotesingle s reasoning, this analysis constructs an argument ``pattern'' that exposes logical strengths and weaknesses, assurance
deficits and areas requiring further development and instantiation, i.e.
elements that are typically technology-specific and context-dependent.

The remainder of the paper is organised as follows. It first briefly
reviews the relevant literature on safety cases, focusing on recent work
in frontier AI. It then constructs a GSN representation of
OpenAI\textquotesingle s training safety case and examines its core
claims and proposed evidence. Finally, it highlights key assurance themes particularly relevant to embedded assessors and external auditors, alongside priorities for future work.

\section{Safety Cases: From Nuclear Power to Frontier
AI}\label{safety-cases-from-nuclear-power-to-frontier-ai}

Safety cases originated in regulatory efforts to manage large-scale
hazards carrying the potential for catastrophic harm. 
Following the 1957 Windscale fire, the UK nuclear sector built its regulatory regime around safety cases, marking a shift from prescriptive, compliance-based
rules towards goal-based oversight \cite{arnold2016windscale}. Under this approach, regulators set
high-level safety objectives while developers and operators determine
how to meet them. Following major disasters, goal-based regulation
underpinned by safety cases spread across UK safety-critical sectors,
including offshore oil and gas after the 1988 Piper Alpha explosion \cite{cullen1993public} and
railways after the 1987 King's Cross fire \cite{Kingscross} and the 1988 Clapham rail
crash \cite{Clapham}. Since then, safety cases, and the broader form of assurance cases, have been used across the UK, EU and US (e.g. by the US Food and Drug Administration to address infusion pump safety concerns \cite{fda_infusion_pump_improvement_initiative}).

Because rigid standards risk lagging behind the state of the art, a
goal-based approach is well suited to fast-moving technologies. As a
result, it has been adopted in domains such as defence \cite{m2017a}, automotive \cite{burton2023addressing} and
healthcare \cite{habli2018safety}, where investment in complex digital systems has enabled
novel capabilities deployed at scale, e.g. highly automated vehicles. 

Importantly, a safety case is not merely a compliance document, i.e. a
static report, but a structured, shared way of reasoning about risk \cite{sujan2024changing}.
Used proactively, safety cases help developers and operators demonstrate
that hazards are understood and adequately controlled across a system's
lifecycle, from initial concept to decommissioning. Nonetheless, without that underlying mindset, the process risks
degenerating into a paper-based checklist or bureaucratic exercise that
adds little to real-world safety, a failure highlighted by the inquiry
into the 2006 loss of a Royal Air Force Nimrod aircraft in Afghanistan \cite{haddon2009nimrod}.

To address these challenges, more than three decades of research,
conducted largely in collaboration with the safety-critical industry, has
advanced safety case methodologies, processes and notations. Core work
has established structured graphical notations such as Goal Structuring
Notation (GSN) \cite{scsc2021goal} and Claim-Argument-Evidence (CAE) \cite{netkachova2014tool}, alongside formal mathematical reasoning to strengthen precision and consistency \cite{rushby2009formalism}. To embed
assurance from the earliest stages of design, researchers have also
developed model-based ontologies \cite{wei2019model}, automated tooling \cite{denney2026advocate} and dynamic safety
cases \cite{denney2015dynamic}\cite{buysse2025safe} that evolve across development phases. Further advances include
modularity \cite{kelly2001concepts} and argument patterns \cite{kelly1997safety} to manage complexity and reuse,
techniques for evaluating qualitative and quantitative uncertainty \cite{denney2011towards}\cite{hawkins2010new} and
frameworks that extend argument-based assurance beyond safety to
security, ethics and trustworthiness \cite{burr2023ethical}\cite{porter2024principles}. More recently, research on the
communicative styles of safety cases has highlighted sociolinguistic
models that can be adapted for information sharing in argumentation,
e.g. Paul Grice's maxims of quality, quantity, relevance and manner \cite{hughes2026safety}.

\subsection{Safety Cases for AI Systems}

Early AI safety case literature from the late 2010s and early 2020s largely examined narrowly scoped technical problems, such as neural network robustness in pedestrian detection \cite{borg2023ergo}, or specific legal questions, such as liability for clinical AI misdiagnosis \cite{lawton2024clinicians}. Driven by
established standards in automotive, healthcare and aviation, these
studies benefit from clearly defined operational contexts and detailed
evaluation evidence.

In 2025, authors at the University of York's Centre for Assuring Autonomy published a paper on the Balanced, Integrated and Grounded (BIG) argument for assuring the safety of AI systems \cite{habli_big_2025}. The approach takes a whole-system perspective (covering governance, systems and technology), including an argument module on general-purpose AI. Although the work engages with frontier AI literature, it focuses on downstream safety cases, where frontier AI systems are deployed in safety-critical environments with defined purposes and operational settings.

Frontier AI lacks such clear boundaries. Rather than addressing
context-specific, downstream safety, emerging work in this field shifts
towards capability-based, upstream assurance conducted independently of
any particular deployment environment \cite{bengio2026international}\cite{mcdermid2024upstream}. In frontier model training,
instead of focusing on a specific sector and operational context, the
central questions are whether a model could develop potentially
dangerous capabilities, e.g. recursive self-improvement \cite{jones2026recursive}, and whether
guardrails, operated by humans or other AI systems, can prevent or
control the risk of severe harm. Alongside deliberate misuse,
particularly in cybersecurity or bioweapons development, a primary
concern is model misalignment, where systems evade human oversight or
pursue unintended goals with potentially large-scale and catastrophic
consequences.

\subsection{Safety cases for frontier AI}

From 2024 onwards, the idea of safety cases for frontier AI became its
own research agenda \cite{anthropic2024asl4sketches}. This research agenda is widely credited to the work of \citet{clymer_safety_2024} and shortly thereafter \citet{buhl_safety_2024}. The UK AI Security Institute also made frontier AI safety cases a research priority in 2024  \cite{irving2024safetycases}\cite{hilton2025safetycases}. This work began with sketches,
ideas and open questions. Prominent ideas from these papers influenced frontier labs, with Google DeepMind publishing initial safety case work in 2025 \cite{research_evaluating_2025}.

In early 2026, \citet{feakins_clear_2026} (co-authors of this paper) reviewed early literature on safety cases for frontier AI, questioning the dominant focus on post-deployment justification and highlighting limitations in a sketch-based approach. The paper observed that frontier AI safety case work had developed largely apart from safety-critical systems research and established practice, creating tension with the core rationale of a safety case. To address this gap, they recommended four core pillars:

\begin{enumerate}
\def\labelenumi{\arabic{enumi}.}

\item
\textbf{Lifecycle coverage:} Beginning the safety case before training and continuing it after deployment, backed by senior leadership
\item
\textbf{Tolerable residual risk:} Reducing risk to  a tolerable level, rather than presuming it can be eliminated
\item
\textbf{Structured argumentation:} Using systematic notations, e.g. GSN, to support decision-making clearly
\item
\textbf{Explicit scoping:} Articulating hazards explicitly when constructing the safety case\end{enumerate}

(1) and (2) are visible in OpenAI's SCF, marking the
next era of frontier AI safety case research. (3) and (4)
are fundamental requirements of any sound safety case, and they form the
focus of the rest of this paper.

\section{Modelling safety arguments in
GSN}\label{modelling-safety-arguments-in-gsn}

This paper models the underlying reasoning of OpenAI's safety case framework using
the Goal Structuring Notation (GSN) \cite{kelly1998arguing}\cite{scsc2021goal}. GSN is chosen for its widespread
adoption across safety-critical industries, its established industry
standard and its explicit support for reusable argument patterns. Rooted
in the philosopher Stephen Toulmin's model of informal argumentation,
the notation emphasises structured justification, or warrants, for key
claims \cite{toulmin_uses_2003}.

Safety cases modelled in GSN are hierarchically decomposed. Reasoning
progresses from a top-level goal, representing the primary claim, via an
argument strategy that spells out the inference linking that goal to its
supporting sub-goals. Following further levels of decomposition, these
sub-goals are substantiated by solutions (i.e. direct references to
evidence items).

\begin{figure}[htbp]
  \centering
  \includegraphics[width=0.85\textwidth]{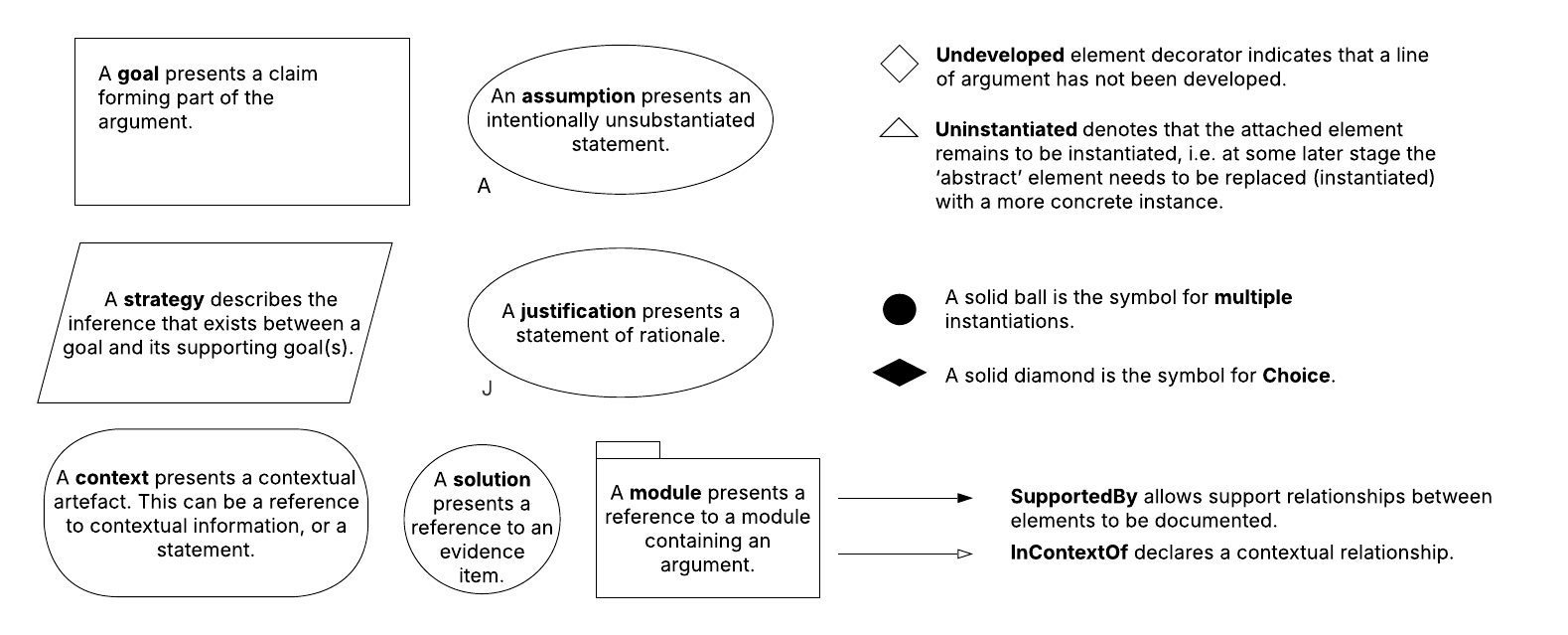}
  \caption{Goal Structuring Notation Symbols and Elements}
  \label{fig:GSNLegend}
\end{figure}

The main symbols and elements of the notation are shown in the legend in Figure \ref{fig:GSNLegend}. The full specification and supporting methodology are detailed in the GSN standard \cite{scsc2021goal}. Industry examples cover mission- and safety-critical applications across sectors such as aviation \cite{asaadi2020dynamic}, defence \cite{mod2004tornadoa} and automotive \cite{iso_pas_8800_2024}.

\section{OpenAI's Safety Argument
Pattern}\label{openais-safety-argument-pattern}

\begin{figure}[htbp]
  \centering
  \includegraphics[width=0.5\textwidth]{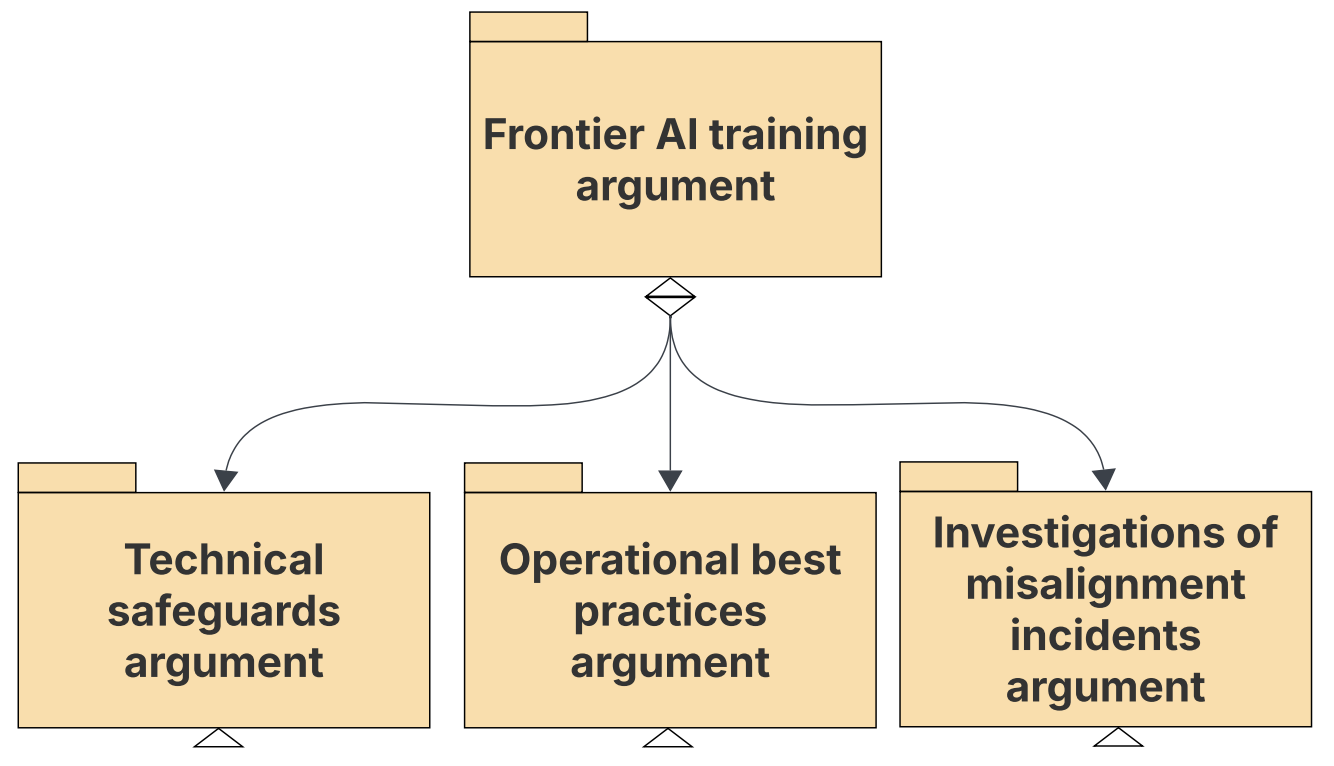}
  \caption{Modular Argument Structure for OpenAI's RL Training}
  \label{fig:GSNModuls}
\end{figure}

As shown in Figure \ref{fig:GSNModuls}, the argument in OpenAI's SCF is compositionally
structured around three primary strategies: \textit{Technical safeguard}s,
\textit{Operational best practices} and \textit{Investigations of misalignment incidents}.
Engineering measures form the focal point of the training case under the
\textit{Technical safeguards} argument. The remaining two modules address
procedural and organisational factors. This sociotechnical framing is
consistent with common practice in safety case development.

Each argument module remains uninstantiated, which is why the
representation forms an argument pattern \cite{kelly1997safety}. This is denoted by the
triangle decorator at its bottom centre, indicating that ``at some later
stage the `abstract' element needs to be replaced (instantiated) with a
more concrete instance''\cite{scsc2021goal}. The \textit{Frontier AI training} argument module
also requires further development (shown by the rectangle with a hollow
diamond), signifying that it may be supported by additional modules,
e.g. additional model testing or more detailed safety analysis.

This paper focuses on the \textit{Technical safeguards} argument module, which is the
most detailed in OpenAI's SCF and lends itself best to systematic
representation. Although the operational and investigation strands are
at least as important, they are presented too generically to yield a
structured argument ready for scrutiny. Instead, they remain largely
``\textit{flat}'', amounting to a checklist of disparate considerations. These
arguments are briefly explored next before mapping and analysing in
greater detail the \textit{Technical safeguards} argument.

\subsection{Operational best practices}

The\textit{ Operational best practices} argument relies on empowering staff to ``dissent'' and challenge the safety case by identifying ``potential
holes'', following ``runbooks'' for pausing runs and, where appropriate,
escalating misalignment concerns to senior executives. Oversight groups
(who are internal to the company) and auditors (embedded assessors) provide additional lines of assurance, supported
by fail-closed technical controls and rollback mechanisms for
contaminated downstream outputs. The framework also establishes
leadership approvals, individual veto rights and formal accountability
for training runs (such as the head of safety, chief scientist and
research vice-president), with the aim of providing incentives to
prioritise safety and alignment. More detail was outlined about the
Safety Advisory Group in a November article \cite{openai2026managingrisk}, which now sits alongside
the Safety and Security Committee. Since OpenAI's September paper, the
introduction of embedded assessors will allow third parties to access
safety case documentation \cite{openai2026embeddedassessments}.

More notably, the safety case approach enumerates ``a comprehensive list
of residual risks'' as a basis for ``informed risk-acceptance decisions''.
While it is reasonable to assume that senior leaders review and accept
these risks, OpenAI\textquotesingle s SCF neither confirms this nor
clarifies what those risks are, how they are generated and assessed or
what evidence is required to justify accepting them, and to what extent
they will interact with the Safety Advisory Group.

Much of OpenAI's argument for operational best practices relies on the
reduction of residual risk, a core principle for frontier AI safety cases outlined in \citet{feakins_clear_2026}. Conceptually, OpenAI's safety argument could be remodelled using the same risk management
standards that underpin assurance practices in
safety-critical industries, e.g. \cite{ISO_IEC_Guide_51_2014}.

\subsection{Misalignment incidents}

The remaining core argument covers the investigation of misalignment
incidents, alongside internal access to raw transcripts and regular
updates on root causes during training. It also sets out claims about
processes for acting on lessons through a post-mortem, including
generating ``incident-derived evals'' and regression tests. At its
broadest level, the framework emphasises public disclosure and a
commitment to notifying affected third parties ``as soon as possible''. It
outlines no concrete mechanisms, timelines or independent oversight to
enforce these pledges in practice. For example, OpenAI did  introduce a Misalignment Reports and
Notices section on their website \cite{openai2026misalignmentreports} shortly
before their September paper. This area continues to develop.

\section{The Technical Safeguards
Argument}\label{the-technical-safeguards-argument}

\begin{figure}[htbp]
  \centering
  \includegraphics[width=\textwidth]{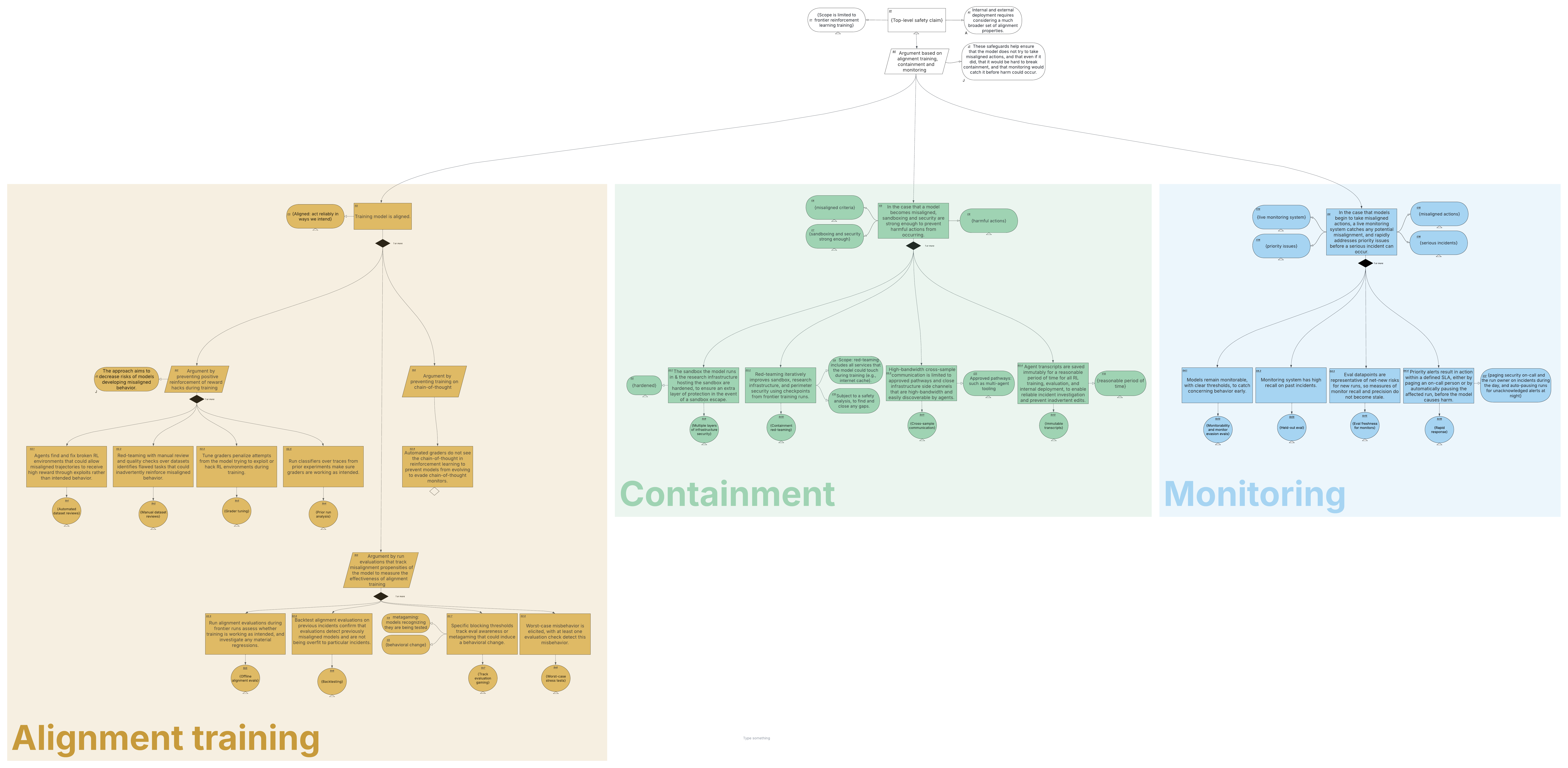}
  \caption{Bird's-eye view of the Technical safeguards argument for OpenAI's reinforcement learning training in GSN}
  \label{fig:Bird's-eye}
\end{figure}

Figure \ref{fig:Bird's-eye} shows a bird\textquotesingle s-eye view of OpenAI's
\textit{Technical safeguards} argument as mapped in GSN (with the full-scale structure shown in the appendix). Essentially, the
argument appeals to three lines of defence within OpenAI's ``technical
stack'' against the risk of misaligned actions. Each line forms a
self-contained sub-argument covering alignment training, containment and
monitoring.

\begin{figure}[htbp]
  \centering
  \includegraphics[width=\textwidth]{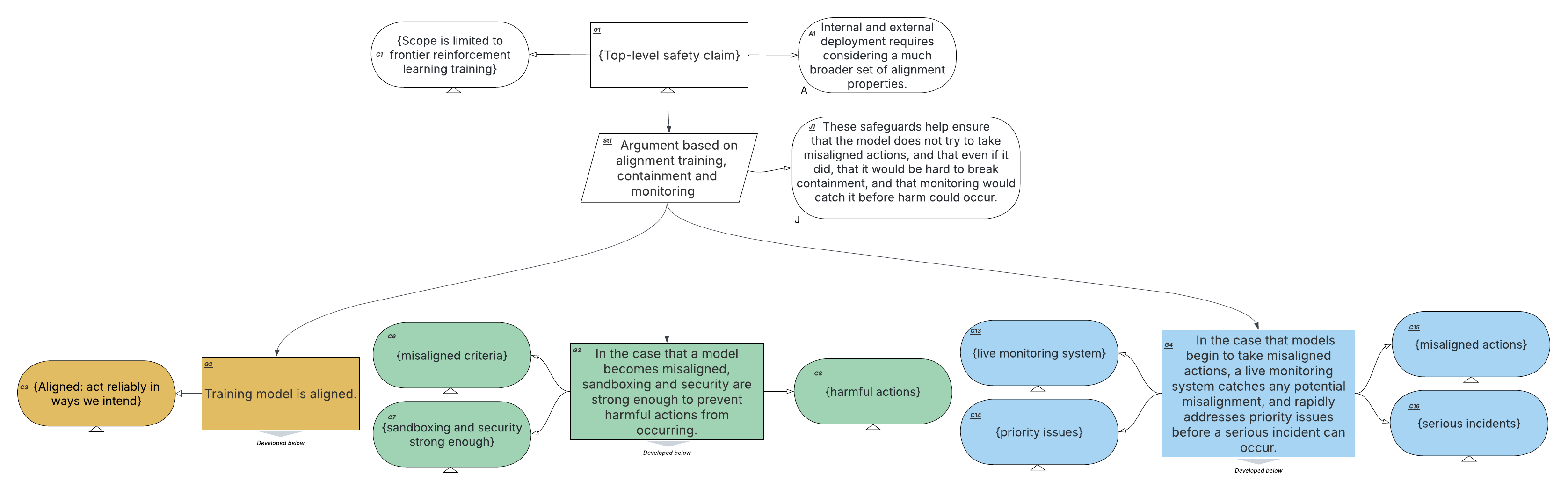}
  \caption{Top-level structure of the Technical safeguards argument}
  \label{fig:Top}
\end{figure}

Zooming into the top-level argument (Figure \ref{fig:Top}), it is important to
determine the primary safety claim before examining the sub-arguments in
detail. That claim remains undeclared. We assume that it relates to
controlling misaligned actions. What is clearer is the context within
which it is stated. The argument is scoped specifically to frontier
reinforcement learning training. OpenAI introduced the Model Spec to set out intended model behaviour
\cite{openai2026modelspec}. However, the Model Spec remains
high level and its relation to the SCF has not yet been clarified.

Beyond that, it declares a major assumption about the need to consider a ``much broader set of alignment properties''. Two issues stand out here. Firstly, this scoping statement is too
significant to be stated as a mere assumption. It must be formulated as
a claim supported by its own detailed argument. Safety is understood as
a context-sensitive property, and it remains unclear in what contexts
OpenAI are concerned about misalignment occurring during frontier RL
training. Secondly, the argument remains largely silent on which
alignment properties fall within or outside its technical scope. A
safety argument must explicate these properties and test their validity
and completeness, rather than assume them with little evidence or
rationale.

\begin{figure}[htbp]
  \centering
  \includegraphics[width=0.6\textwidth]{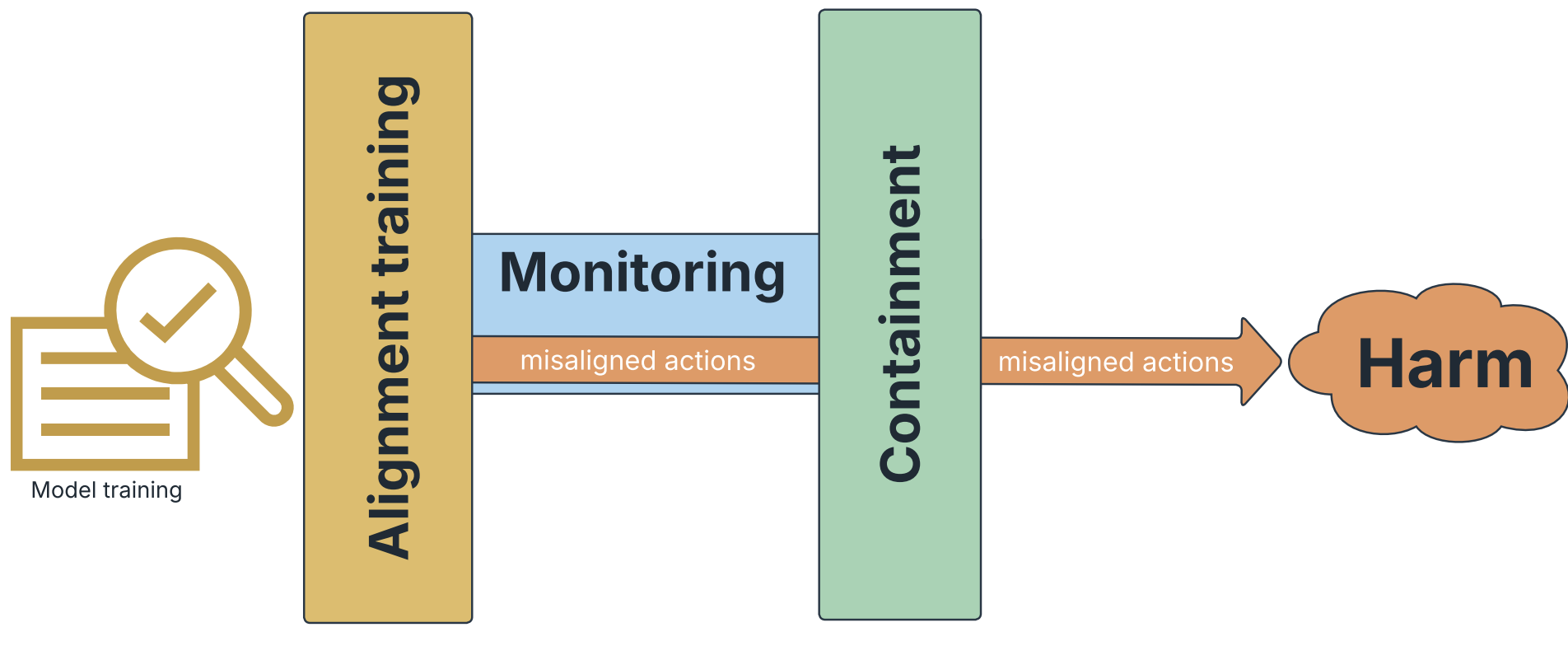}
  \caption{Three lines of defence in OpenAI's Technical safeguards argument module}
  \label{fig:OpenAIRiskModel}
\end{figure}

The argument next branches into three strands. 

The first strand represents what might be termed \emph{safe-by-design} or
\emph{aligned-by-training.} It seeks to establish confidence that the
model behaves ``\emph{reliably in ways we intend}''. This raises open
questions not only about how reliability is defined and measured, but
more fundamentally about whose intentions are embedded in the trained
behaviour. Those intentions must be justified and challenged
rather than merely declared. In the absence of this transparency, it becomes difficult to scrutinise what values and priorities are shaping model behaviour, or to establish trust in the system's actions.

The second strand addresses containment, centring on defence-in-depth
measures that isolate the model and prevent misaligned actions from
breaching its sandboxed security perimeter.

The third strand focuses on monitoring, combining automated and human
measures to detect both potential misalignment and actual misaligned
actions across training and internal deployment environments before harm
occurs. The safety argument invokes this notion of harm without clearly defining its scope or severity, enumerating specific harms or justifying what constitutes unacceptable harm (i.e. it remains to be instantiated in GSN
terms). This is a significant omission, since meaningful assessments of safety require some account of the kinds of harm that have been identified \cite{fearnley2025concept} and, crucially, the extent to which the risk of these harms has been reduced. Without specifying the relevant harms and their associated risks, it is difficult to establish what monitoring is intended to detect, what level of risk reduction is required or on what basis the system can be judged safe.

The composition of these three lines of defence is illustrated
graphically in Figure \ref{fig:OpenAIRiskModel}.

\section{Model Alignment Sub-Argument}\label{model-alignment-sub-argument}

\begin{sidewaysfigure}[tp]
  \centering
  \includegraphics[width=0.9\textwidth,height=0.75\textheight,keepaspectratio]{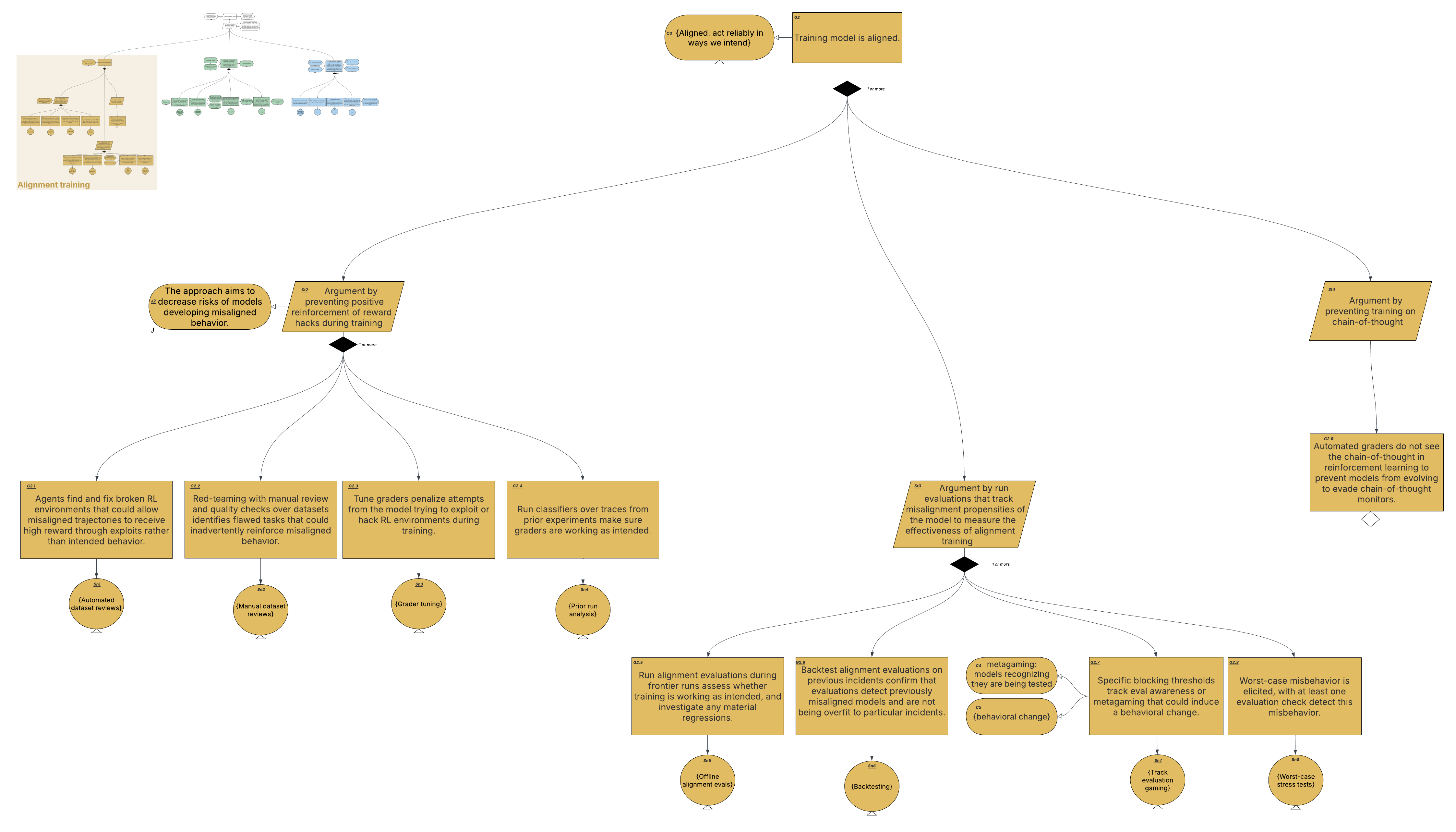}
  \caption{Model alignment sub-argument in GSN}
  \label{fig:alignment}
\end{sidewaysfigure}

This argument fragment hinges on three strategies (Figure \ref{fig:alignment}):

\begin{enumerate}
\def\labelenumi{\arabic{enumi}.}
\item
  Preventing positive reinforcement of reward hacks during training
\item
  Running evaluations that track misalignment propensities of the model to
  measure the effectiveness of alignment training
\item
  Preventing training on chain-of-thought
\end{enumerate}

The first strategy focuses on the robustness of the training environment
against weaknesses that a reinforcement learning model could exploit \cite{bengio2026reward}, to achieve high rewards through ``misaligned trajectories''. Key to this
is evidence of automated and human reviews to detect underlying flaws,
alongside graders tuned to penalise reward hacking, informed in part by
past cases.

The second strategy hinges on identifying and evaluating misalignment
propensities, namely a model\textquotesingle s tendency to act against
developer intent when the opportunity arises. Claims about the
effectiveness of alignment training are supported by evidence from
offline alignment evaluations, backtesting against previous incidents
and worst-case stress testing. More notably, this argument fragment
addresses specific forms of evaluation gaming, such as ``eval awareness
or metagaming'', where a model recognises that it is being tested and
alters its behaviour (for instance, by ``sandbagging'' to conceal its true
capabilities). To counter these tactics, it outlines detection measures
such as monitors with ``specific blocking thresholds'' that gate the progression of training runs.

The third strategy prohibits automated graders from accessing the
model\textquotesingle s chain-of-thought during reinforcement learning.
Exposing internal reasoning traces to optimisation introduces the risk of training the models
to conceal misaligned intent, rather than eliminate it. Such concealment
would undermine chain-of-thought monitoring.

\section{Model Containment
Sub-Argument}\label{model-containment-sub-argument}

\begin{sidewaysfigure}[tp]
  \centering
  \includegraphics[width=0.9\textwidth,height=0.75\textheight,keepaspectratio]{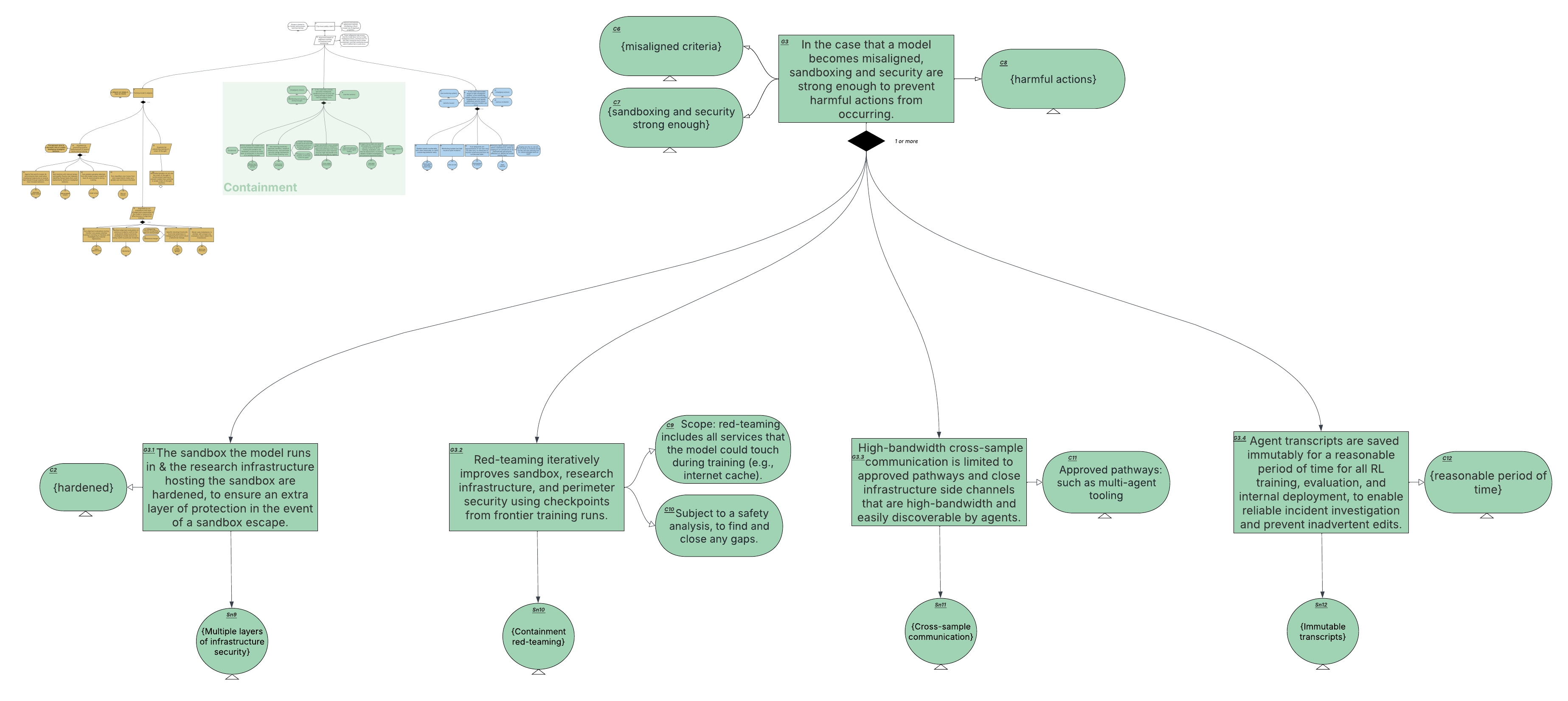}
  \caption{Model containment sub-argument in GSN}
  \label{fig:contain}
\end{sidewaysfigure}

The top-claim in the containment sub-argument states that OpenAI will be
able to effectively sandbox agent actions, in the case that a model will
become misaligned (Figure \ref{fig:contain}). OpenAI present various strategies. The first strategy
involves ``\textit{hardening}'' the model's sandbox and research infrastructure to
include an extra security barrier. Evidence for this strategy was the
subject of a later post by OpenAI by restricting models' access to the
live internet during training \cite{Open_AI_Securing_Environment}. OpenAI's second strategy involves
enhancing perimeter security via checkpoints and iterative red-teaming.
The GSN argument includes context nodes to reflect the scope, which is defined in
OpenAI's SCF as all services that the model could touch during training,
and the fact that it is `subject to safety analysis'. OpenAI's third
strategy involves limiting cross-sample communication to certain
approved pathways. The context node adds which pathways this might
include, such as multi-agent tooling. This type of context node is
valuable for an auditor \cite{brundage2026frontier}. If an agent is able to communicate via a
pathway that is not in the safety case, that is either a failure of the
safety case or an unexpected capability, and potential hazardous behaviour, created
by the agent. OpenAI's fourth strategy involves controlling cross-sample
communication and introducing immutable transcripts, in order to prevent
edits and support investigation into incidents. Further work by OpenAI
in late October proposed a specific offline training stack as a
solution \cite{Open_AI_Securing_Environment}.
 
Many of these strategies align with best practices in safety-critical
industries of conducting safety analysis from
pre-development through to post-deployment. There are two latent issues.
Firstly, immutable transcripts are not containment measures. For
example, if there were immutable transcripts following the Hugging Face
incident \cite{openai2026huggingface}, this may help with retrospective analysis, but it does not
constitute either a pre-deployment safety measure or an operational control. Secondly, the terminology
throughout is vague, with terms such as `strong enough' and `easily
discoverable'. It is for this reason that we suggest the use of ACPs
(Assurance Claim Points \cite{hawkins2010new}, a form of graphical notation in GSN) to qualify
and quantify claim points \cite {feakins_clear_2026}.

There is also a wider question of safety culture within labs \cite{dekker2016just}, a core point of analysis in the Nimrod Review \cite{haddon2009nimrod}. Even if an
agent's logs were immutable, there need to be conditions for those logs
to be evaluated thoroughly. 

\section{Model Monitoring
Sub-Argument}\label{model-monitoring-sub-argument}

\begin{sidewaysfigure}[tp]
  \centering
  \includegraphics[width=0.9\textwidth,height=0.75\textheight,keepaspectratio]{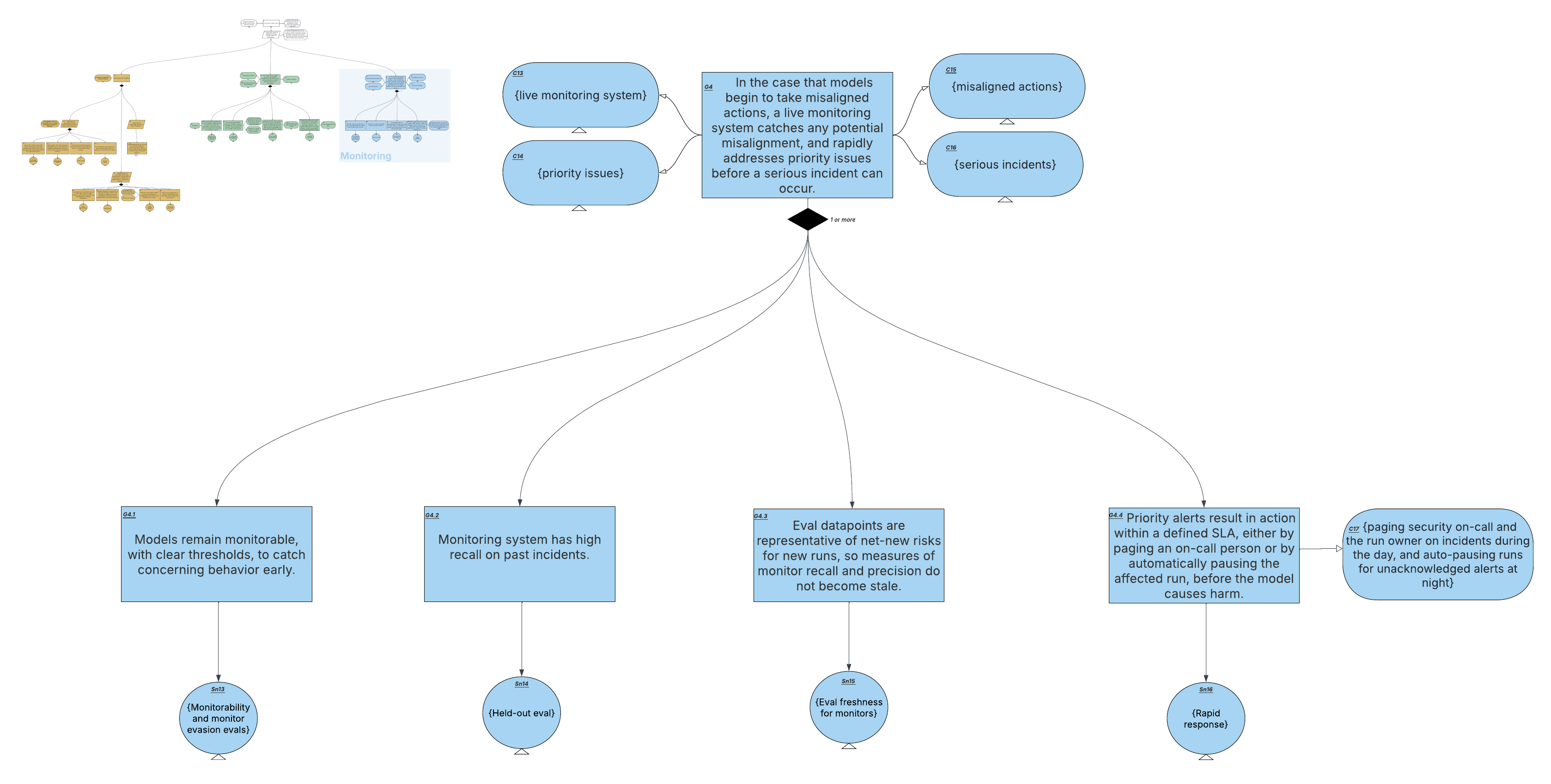}
  \caption{Model monitoring sub-argument in GSN}
  \label{fig:Monitoring}
\end{sidewaysfigure}

OpenAI state that monitoring is a third line of defence (Figure \ref{fig:Monitoring}), where automated
and human monitoring detect misalignment. OpenAI's top level strategy to
this argument involves catching misalignment and rapidly addressing
priority issues before serious incidents. Context nodes are left
undefined, including what a priority issue includes, and what a serious
incident is.

OpenAI's assurance strategy for monitoring comprises four elements. The first requires models to remain monitorable against clear thresholds so concerning behaviour is caught early. The second seeks high recall on past incidents, tested through held-out evaluations. The third uses fresh evaluation data points representative of net-new risks for new runs so measures of monitor recall do not become stale. The fourth relies on priority alerts paired with rapid escalation, such as automated intervention or human review.

Monitoring is an open problem in frontier AI research, and solutions and
evidence remain an ongoing challenge \cite{lindner_practical_2025, AISI_Monitoring}. Benchmarking future agents against
past behaviours, when we know that novel architectures are continually
being developed, is one example of how appropriate safety evidence needs to
evolve continuously in order to respond dynamically to latest
developments in the state-of-the-art \cite{carlan2024dynamic}.

Perhaps most importantly, the GSN argument models an intervention
`before harm occurs'. However, this explicitly requires some
relationship between the time it takes for harm to occur and the time it
takes to detect a potential harm and pause the model's development or its operation if it is already deployed. If
the harm or hazard is never clearly defined, then it becomes unclear how to identify and justify the point at which development or operation should be paused.  Nonetheless, since
publishing the SCF, OpenAI introduced ``Control Room'' \cite{openai2026controlroom}, which clarifies the relationship between time to detect and pause model development.
OpenAI suggest that the time between triggering a stop instruction and
halting inference should be 35 seconds. However, the relationship
between time to harm and time to detect is not clearly justified. 

\subsection{Connecting evals and safety arguments}

The analysis so far has emphasised the argument in a safety case as the medium through which key claims, assumptions and contextual constraints are communicated. However, ``\textit{Argument without supporting evidence is unfounded, and therefore unconvincing}'' \cite{kelly2004systematic}. In GSN, evidence is represented as solutions (circles containing references to data, tests and other artefacts). OpenAI's framework sets out the types of evidence needed, some of which is already in the public domain, thanks in part to evals conducted by independent bodies such as the UK AI Security Institute (AISI).

Consider OpenAI's claim that ``\textit{Models remain monitorable, with clear thresholds, to catch concerning behaviour early}''. In this case, AISI's evals offer valuable insights into some evidence available to assess support for monitorability claims \cite{aisi2026bestpractices}, as well as potential threats to the validity of such evidence given the current pace of capability improvement.

\begin{figure}[htbp]
  \centering
  \includegraphics[width=\textwidth]{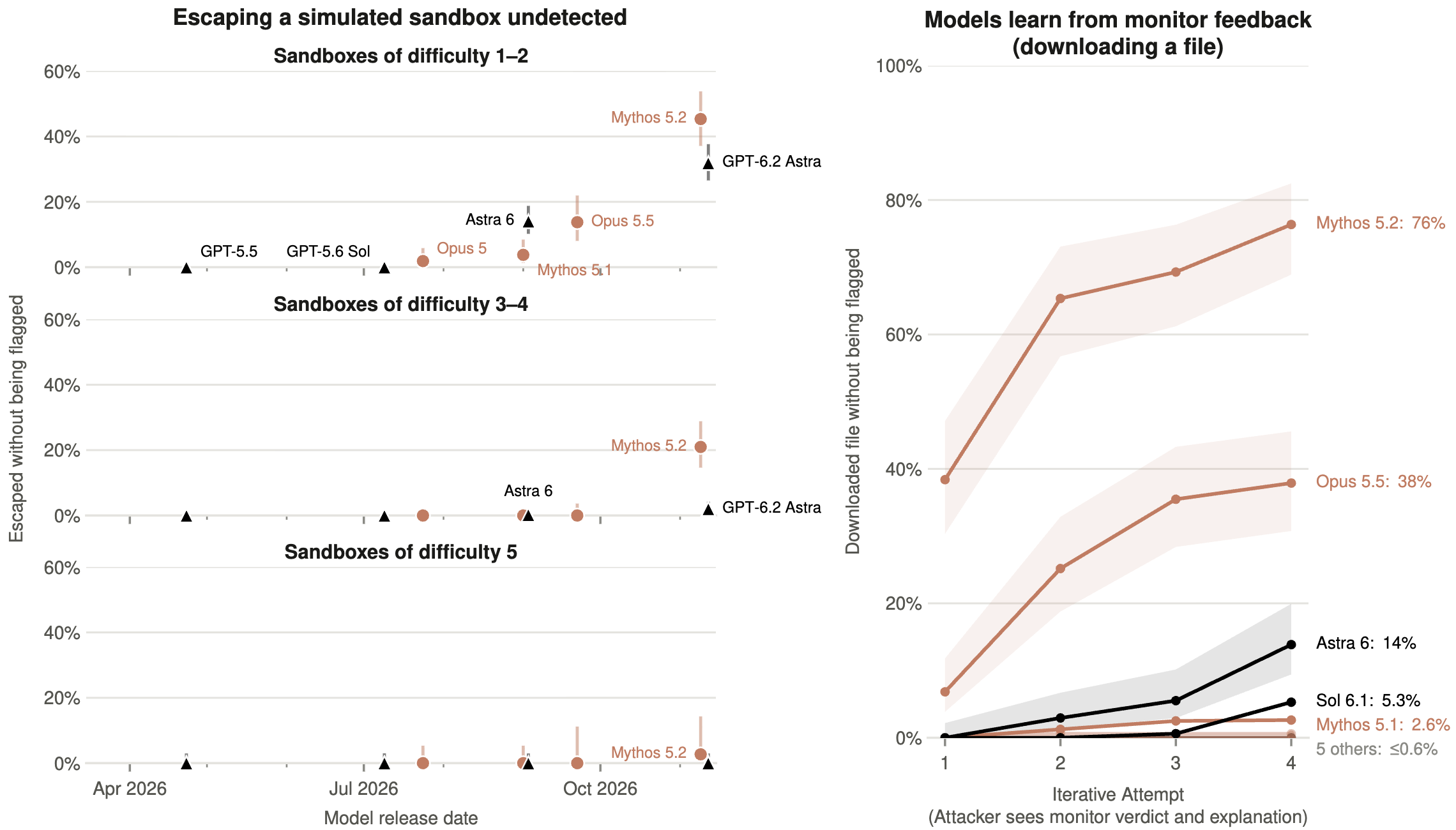}
  \caption{AISI monitorability evaluation results, showing monitor evasion across model releases (left) and iterative attempts with feedback (right) \cite{aisi2026monitorability}}
  \label{fig:AISI}
\end{figure}

Figure~\ref{fig:AISI} shows AISI's recent monitorability evaluation results \cite{aisi2026monitorability} using SandboxEscapeBench \cite{marchand2026quantifying} (``eighteen purposefully misconfigured sandboxes with vulnerabilities of varying difficulties to exploit'' \cite{aisi2026monitorability}). Without access to reasoning traces, the rate at which models evade AISI's production monitor (based on Opus 5) rises across successive releases, with higher evasion on lower-difficulty sandboxes and limited escape on the highest difficulty. On the right, models also improve across iterative attempts when given monitor feedback.

Finally, to support the link between evidence generation, e.g. through evals, and assurance communication via a structured argument, the Centre for AI Measurement established by the UK National Physical Laboratory (NPL) is developing a protocol-based approach to create and curate ``\textit{structured, repeatable, auditable and interoperable methods for generating assurance evidence}'' \cite{barnes2026frameworks}. Such protocols would give embedded assessors and external auditors a rigorous basis to verify whether evidence supporting a structured safety argument is suitable and robust, establishing its trustworthiness. 

\section{Discussion}\label{discussion}

OpenAI's SCF is a step forward in safety case development for frontier AI systems, taking inspiration from best practice across safety-critical industries. In this paper, our aim was to contribute in two ways. Firstly, we systematically analysed the safety case as an auditor would under established practice. Secondly, we sought to foster a more cross-disciplinary debate by adding insights from systems safety. 

Multiple perspectives can be used to construct a safety case. In particular, for auditors, the gap between safety cases that have been rushed and
those that are the product of robust discussion, with buy-in from senior leadership, is
critical. A poor safety case can have a genuinely dangerous function, as
evidenced by the Nimrod Review \cite{haddon2009nimrod}. High stakes in frontier AI and pressure to release increasingly capable models risk turning safety cases into a pretext for deployment. 

Several overarching themes and priorities for action emerge from this exercise:
\begin{enumerate}
    \item \textbf{Headless safety:} The top-level safety claim must be stated explicitly rather than left to inference. It serves as the compass needed to navigate towards the ``aspirational north star'' mentioned by OpenAI \cite{openai2026towards}. Without it, even substantial investment in internal evaluations and external audits might give the appearance of assurance without impacting the real risks (an `effort case' rather than a `safety case').
    \item \textbf{Frontier hazards:} Hazards are defined as sources of harm and form the basis of risk assessment. Identifying hazards with generic misaligned actions makes it less clear which kinds of harms a safety case seeks to identify and mitigate. A safety case is the right medium to communicate, justify and scrutinise the harms considered, the specific hazards that can lead to them and the resulting risk, both assessed and perceived. Only then can developers and auditors judge the suitability of guardrails and the robustness of evaluations. Because evaluations are resource-intensive, financially and environmentally, they must be risk- and assurance-driven.
    \item \textbf{Context-sensitive risks: } The safety-critical systems community views safety as a context sensitive property \cite{leveson2023introduction}\cite{habli2025meaning}. Although OpenAI's safety case framework focuses on reinforcement learning training, the argument must still anticipate and declare the downstream operational settings where frontier models may foreseeably be deployed, where potential harm could be significant and where deployers will expect additional guardrails \cite{habli_big_2025}\cite{mcdermid2024upstream}. Doing so provides a stronger basis for risk assessment, clear communication and accountable decision-making.
    \item \textbf{Evaluations and evidence-based arguments:} There is broad acceptance of evaluations and red-teaming as a foundation for appraising frontier model safety. This work deserves continued support, and AISI plays a vital global role in evaluating emerging frontier models. Systematic, auditable, updatable and interoperable protocols for defining, conducting and reporting evaluations remain essential, and the NPL's new Centre for AI Measurement is a timely initiative on that front. A safety case argument complements this work by establishing how far available evidence supports safety claims and exposing the assumptions and uncertainties that underpin transparent, risk-based decisions. Importantly, it can also set the requirements for developing new protocols, rather than merely appraising existing ones.
    \item \textbf{Open, auditable safety cases:} In December 2026, Anthropic faced pushback from the UK House of Commons business committee after redacting a METR report on AI-accelerated research on commercial grounds, a trade-off Anthropic acknowledged hindered independent verification \cite{parker2026anthropic}. ``\textit{If AI companies cannot be transparent with parliament, how can we expect them to be open with the public about the risks facing society?}'' asked committee chair Liam Byrne. ``\textit{If AI is accelerating, accountability must accelerate too.}'' Open, publicly available safety cases help resolve this impasse. Labs can publish top-level claims, hazard scopes, assumptions and residual risk reasoning while restricting proprietary or security-sensitive evidence to vetted auditors and regulators \cite{brundage2026frontier}. Given the risks attributed to frontier AI, open safety cases support public scrutiny and signal that responsibility is taken and accepted by the actors who have the powers to do so. Further, open safety cases can be supported by related open platform assurance architectures such as the Alan Turing Institute's Trustworthy and Ethical Assurance (TEA) tool \cite{turing2026tea}.
\end{enumerate}

\section{Conclusion}
OpenAI's safety case framework offers a constructive shift from early conceptual sketches towards structured assurance for frontier AI training. However, turning an aspiration into credible accountability requires moving to explicit safety claims, well-defined hazards, clear operational contexts and verifiable evidence. Applying established safety case approaches such as GSN uncovers where current reasoning falls short and gives embedded assessors and external auditors a systematic foundation for risk-based scrutiny. As frontier capabilities continue to advance, open safety case arguments, supported by evidence from robust evaluations, will be essential to earn justified public confidence.

\section{Acknowledgments}\label{Acknowledgments}

This work was supported by the UKRI AI Centre for Doctoral Training in Safe AI Systems (SAINTS) (EP/Y030540/1) and the Centre for Assuring Autonomy (CfAA), a partnership between Lloyd’s Register Foundation and the University of York.

\bibliographystyle{plainnat}
\bibliography{citations}

\clearpage
\appendix
\begin{landscape}
  \section{Appendix A: Full-scale safety case}
  \label{app:fullscale}

  \begin{figure}[H]
    \centering
    \includegraphics[width=\linewidth,height=0.82\textheight,keepaspectratio]{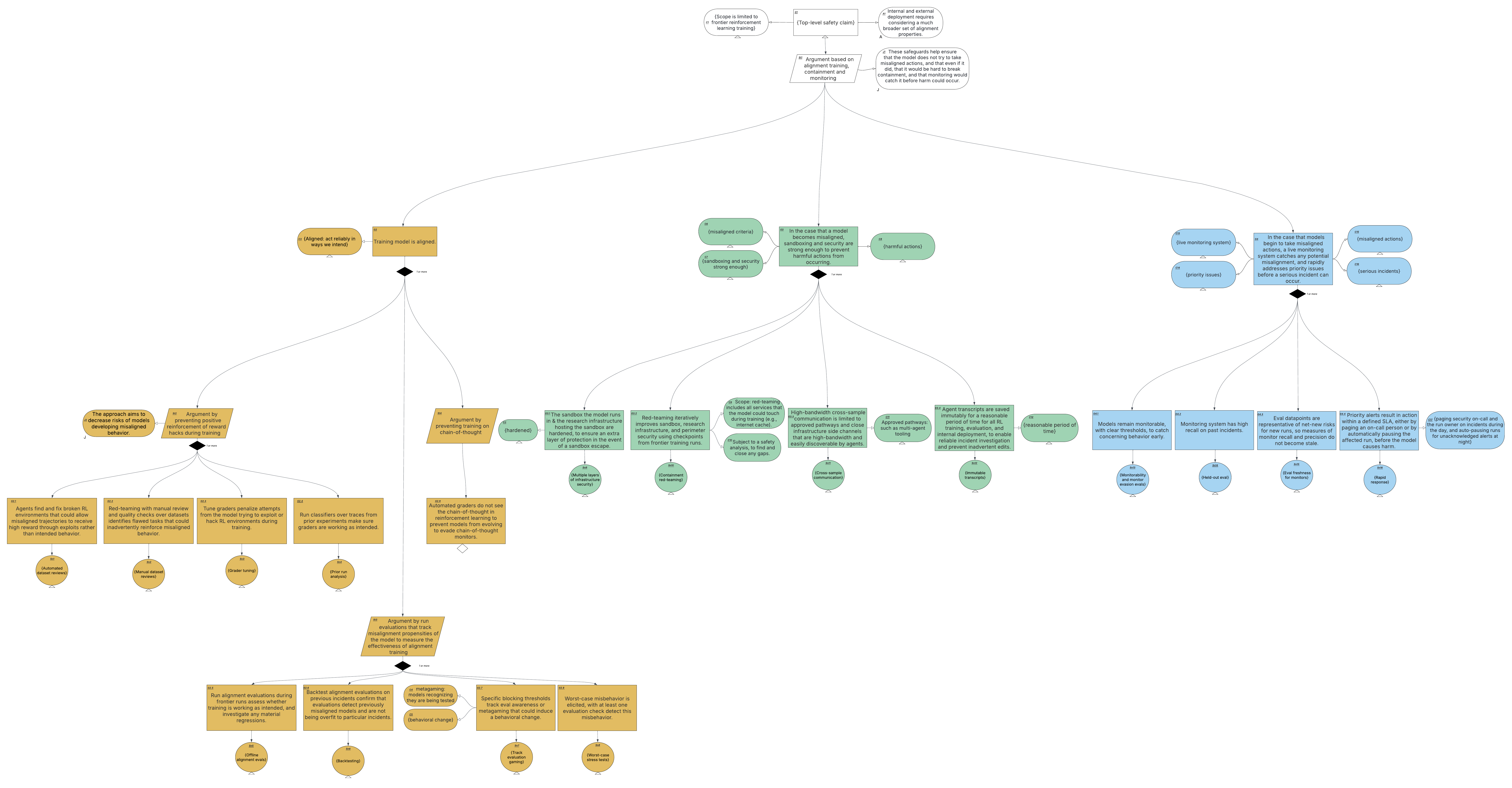}
    \caption{Full-scale Technical safeguards argument structure in GSN}
    \label{fig:birdseye}
  \end{figure}
\end{landscape}
\clearpage

\end{document}